\documentclass[11pt]{article}

\usepackage[preprint]{acl}

\usepackage{times}
\usepackage{latexsym}
\usepackage[T1]{fontenc}
\usepackage[utf8]{inputenc}
\usepackage{microtype}
\usepackage{inconsolata}
\usepackage{graphicx}
\usepackage{booktabs}
\usepackage{amsmath}
\usepackage{amssymb}

\usepackage{fancyvrb}
\usepackage{framed}

\definecolor{promptshade}{gray}{0.94}

\newenvironment{promptbox}[1]
  {%
   \MakeFramed{\advance\hsize-\width\FrameRestore}%
   \nolinenumbers\hfuzz=10pt
   \small\setlength{\parindent}{0pt}\setlength{\parskip}{2.5pt}\raggedright
   \vspace*{-\FrameSep}\noindent\hspace*{-\FrameSep}%
   \colorbox{black}{\parbox{\dimexpr\hsize+2\FrameSep-2\fboxsep\relax}%
     {\color{white}\bfseries #1}}%
   \par\medskip}
  {\endMakeFramed}

\title{FlyAudit: Joint Auditing of E-commerce Images\\with a Decoy-Aware Data Flywheel}

\author{Chenxiao Liu \\ JD.com \\ \texttt{liuchenxiao.3@jd.com}
  \And Jianhu Zhang \\ JD.com \\ \texttt{zhangjianhu@jd.com}
  \AND Tengteng Kong \\ JD.com \\ \texttt{kongtengteng3@jd.com}
  \And Jie Tang \\ JD.com \\ \texttt{tangjie18@jd.com}}

\begin{document}
\maketitle

\begin{abstract}
A product image often forms a shopper's first impression, and a defective
one turns the shopper away, so e-commerce platforms check each image against
fine-grained visual rules before displaying it. The audit must assess
multiple visual dimensions quickly and cheaply, yet both natural designs
fall short: one call per rule multiplies inference cost, and one joint call
over-reports, flagging every suspected violation and rejecting benign
images. Supervision adds a second obstacle: annotators label only the failed
rule, so labels arrive one rule at a time while the deployed decision is
joint. We present \mbox{FlyAudit}, which audits every rule in one structured
call: it lists suspected violations, verifies each with visual evidence, and
emits a fixed-key JSON. We use single-factor rollouts to route examples
to supervised fine-tuning or policy optimization. A second pass with the
frozen supervised model supplies a reference for the decoy reward. The
reward credits correct clearance of benign factors flagged in at least
one reference sample and penalizes listing benign factors with no
such votes. We formalize when single-factor supervision transfers
to a joint decision. FlyAudit achieves image-level reject F1 scores
of 92.85\% on EMIA-Fine and 91.96\% on EMIA-Coarse.
\end{abstract}

\section{Introduction}

E-commerce platforms show products through a few images: white-background
shots, lifestyle scenes, cut-outs, and selling-point graphics, which form
the shopper's first impression; a defective one turns it away, and the
effect compounds across a feed.

Recent multimodal large language models
(MLLMs)~\citep{qwen3.6-27b,gemma2026gemma4,glm2026glm5,deepseek2026v41flash,kimi2026k3,bai2025qwen25vl,qwen2026qwen35omni}
can read an image with its title and reason about both, bringing automated
auditing to platform scale. The audit checks fine-grained visual rules and
any violation blocks the image, shifting the design from per-rule
classifiers to one judge returning a structured verdict. Deploying such a
judge raises two challenges.

First, efficiency: per-rule calls underutilize the GPU, multiply cost, and
can exceed online latency, so the rules should be fused into one call. But a
joint call must resolve coupled rules---a missing product often co-occurs
with a damaged cut-out, and a stitching seam is easily mistaken for a
cut---and it tends to over-report, listing every suspicious rule and then
rejecting a benign image.

Second, improving the auditor from daily online badcases. Annotators here
label only the failed rule, since full joint annotation is slow and noisy,
so the signal grows one rule at a time while the deployed task is joint; a
practical system must turn this cheap signal into joint ability, anchored by
a small fixed joint set that holds the coupling marginal data cannot
identify.

We present \mbox{FlyAudit}, a decoy-aware joint auditor addressing both. One
structured call lists suspected rules, verifies each, and returns the $M$
labels. Rewarding every cleared suspect can favor indiscriminate
listing. We therefore condition credit on a frozen SFT model's
single-factor votes and apply a soft penalty for listing normal
factors it consistently clears. Training data
stratifies both a fixed joint set and per-rule online badcases by rollout
uncertainty into SFT and GRPO layers~\citep{shao2024deepseekmath}. We
formalize when this flywheel transfers: a risk decomposition separates
marginal gains from coupling~\citep{watanabe1960information} and gives the
conditions on badcase slices where marginal supervision reduces joint risk.

Our contributions are as follows:
\begin{itemize}
\item \textbf{We introduce \mbox{FlyAudit}}, a decoy-aware joint auditor: one
$M$-key call audits all rules, a vote-conditioned reward scores suspect selection and clearance, and an uncertainty-driven flywheel grows the training set from
per-rule badcases.
\item \textbf{We formalize when marginal supervision transfers to joint
auditing.} A risk decomposition separates marginal and coupling terms and
gives the conditions under which marginal gains transfer.
\item \textbf{We define an evaluation protocol} using joint and
factor-level labels to separate changes in rejection quality from
changes in suspect selection.
\end{itemize}

\section{Related Work}

\subsection{MLLMs and Content Moderation}
MLLMs pair a vision encoder with a language model trained on image--text
instructions \citep{liu2023llava,chen2024internvl}; recent releases add OCR,
grounding, and long context
\citep{qwen3.6-27b,gemma2026gemma4,glm2026glm5,deepseek2026v41flash,kimi2026k3,bai2025qwen25vl,internvl3,qwen2026qwen35omni}.
Constrained decoding forces schema-valid output, but quality varies
across engines \citep{jsonschemabench}. Content moderation fuses visual and
textual signals \citep{yuan2023moderation,liang2025retrieval}; industrial
systems adapt general models into moderators \citep{zhang2026xuanwu},
retrieve precedent cases to follow policy \citep{lu2026case}, and benchmark
rule application \citep{lu2026rulesafe}, with MLLMs evaluated as moderators
against annotators \citep{levi2025moderators}. Most
settings ask a binary question about the whole item; e-commerce auditing
has coupled fine-grained rules, several violated at once and some
title-dependent, so it needs a structured multi-label verdict in which
false alarms cost as much as misses.

\subsection{Badcase-Driven Iteration}
Active learning queries uncertain samples \citep{settles2009active}, hard
example mining targets current failures \citep{shrivastava2016ohem}, RL with
verifiable rewards turns failures into on-policy updates
\citep{shao2024deepseekmath,deepseek2025r1}, and flywheels retrain on
deployment failures \citep{luo2026flywheel}. Ours is constrained: annotators
label only the failed rule, so data grows one rule at a time while the task
is joint. We stratify joint samples and badcase streams by rollout
uncertainty, add a decoy
reward conditioned on frozen SFT votes, and state when badcases transfer and
where coupling needs direct supervision.

\section{Method}

\subsection{Task definition}

The policy defines seven fine-grained rules, which we call violation
factors---limb top edge, product integrity, pointing line, title match,
cutout, stitching, and cutting---each audited as a binary label. An image
$x$ with title $t$ is assigned $M=7$ labels
$y=(y_1,\dots,y_M)\in\{0,1\}^M$, one per factor. Each label has a
fixed, factor-specific value pair (e.g., intact or damaged); the output is
a fixed-key-order JSON, and the image-level decision aggregates deterministically: any
violation means reject, all normal labels mean pass.

\subsection{Unified prompt and three-step output}

A single-factor prompt carries one rule, the image, and, when relevant,
the title; a multi-factor prompt packs all seven rules into one call and is
the only one used online (Appendix~\ref{sec:prompts}).

\begin{figure*}[t]
\centering
\includegraphics[width=\textwidth]{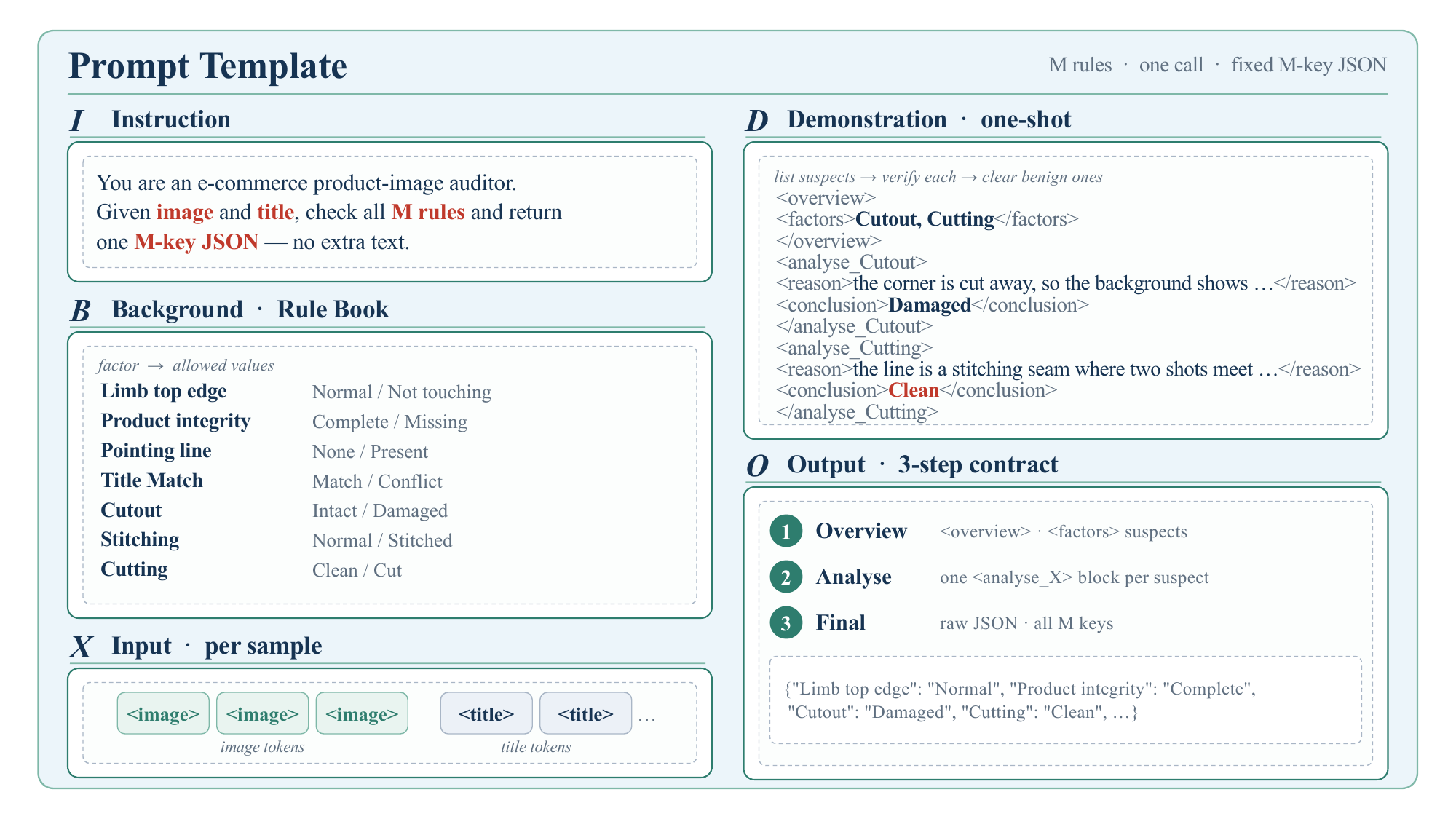}
\caption{The multi-factor prompt: (I) instruction, (B) rule book, (X) image
and title, (D) one-shot demo, and (O) the three-step output contract.}
\label{fig:prompt}
\end{figure*}

Figure~\ref{fig:prompt} shows the multi-factor prompt. \textbf{(I)
Instruction} assigns the auditor role and fixes the seven-factor judgment;
\textbf{(B)} the rule book defines each factor and its allowed values, with
boundary notes for confusable pairs (stitching, cutout, cutting) so one
defect is not counted twice; \textbf{(X)} the input is the image and
title; \textbf{(D) One-shot demo} shows a suspect listed then cleared.

The output has three steps. \textbf{(1) Overview}: \texttt{<overview>}
lists every suspected factor, with no count limit; an omitted factor is
never analysed and can be missed, while an over-listed one can still be
cleared. \textbf{(2) Analyse}: each candidate gets an
\texttt{<analyse\_factor>} block with a \texttt{<reason>} citing visual
evidence and a \texttt{<conclusion>} that confirms or clears it. \textbf{(3) Final}: a raw JSON
object with all $M$ conclusions in fixed key order and legal values. This
is think mode; no-think emits only the final JSON.

\subsection{Objectives and rewards}
\label{sec:objectives}

\textbf{SFT.} With $q=(x,t)$ the prompt and $o$ the target output, SFT
minimizes token-level cross-entropy,
\begin{equation}
\mathcal{L}_{\text{SFT}}(\theta)=
-\,\mathbb{E}_{\mathcal{D}_{\text{SFT}}}
\Big[\sum_{k=1}^{|o|}
\log\pi_\theta\big(o_k\mid q,o_{<k}\big)\Big].
\end{equation}

\textbf{GRPO.} For each prompt $q\sim\mathcal{D}_{\text{GRPO}}$, we sample
$G$ think-mode outputs from $\pi_{\theta_{\text{old}}}$, score each with
\begin{equation}
r^{(g)}=w_1 F^{(g)}+w_2 A^{(g)}+w_3 D^{(g)},
\end{equation}
and normalize within the group,
\begin{equation}
\hat A^{(g)}=\frac{r^{(g)}-\operatorname{mean}_j r^{(j)}}
{\operatorname{std}_j r^{(j)}+\epsilon}.
\label{eq:adv}
\end{equation}
The policy is updated with a clipped importance ratio and a KL penalty to
the SFT reference $\pi_{\text{ref}}$,
\begin{equation}
\begin{split}
\mathcal{J}_{\text{GRPO}}(\theta)=\mathbb{E}\Big[\tfrac{1}{G}\sum_g
&\min\big(\rho_g\hat A^{(g)},\,c_g\hat A^{(g)}\big)\Big]\\
&-\beta\,\mathrm{D}_{\mathrm{KL}}\big(\pi_\theta\,\|\,\pi_{\text{ref}}\big),
\end{split}
\end{equation}
where $\rho_g$ is the likelihood ratio of $\pi_\theta$ to
$\pi_{\theta_{\text{old}}}$ and $c_g$ clips it to
$[1{-}\epsilon,1{+}\epsilon]$.

\paragraph{Format and accuracy.}
The format term $F$ is one for a three-section response with exactly
the $M$ required JSON keys and legal values, and zero otherwise.
Accuracy $A=M^{-1}\sum_i\mathbf{1}[\hat y_i=y_i]$ measures agreement
with the annotated labels ($0$ normal, $1$ violation).

\paragraph{Post-SFT reference votes.}
After data routing and SFT, we freeze the SFT checkpoint. For each
annotated factor $i$ of each GRPO example, we independently sample
eight single-factor verdicts from this checkpoint and cache the number
$b_i$ of violation votes. These counts are fixed during GRPO. The
scorer alone reads them. A zero count measures agreement across these
samples, not the absence of visual ambiguity.

\paragraph{Vote-conditioned decoy reward.}
Let $S$ be the set of distinct, in-scope factors listed in Overview.
Let $C\subseteq S$ contain those with a corresponding analysis that
concludes normal, a normal final JSON label, and a normal gold label.
Define
\begin{align}
 n_+ &= |\{i\in C:b_i>0\}|,\\
 n_0 &= |\{i\in S:y_i=0,\ b_i=0\}|.
\end{align}
The proposed process term is
\begin{equation}
 D=\frac{\min(n_+,2)}{2}
 -\lambda\frac{n_0}{\max(1,|S|)} .
 \label{eq:vote-decoy}
\end{equation}
A correctly cleared normal factor earns credit only if at least one
reference rollout flagged it. Listing a gold-normal factor with zero
votes incurs a soft penalty even if it is subsequently cleared.
Gold violations contribute to neither count. An empty list yields
$D=0$. For $\lambda\geq0$, $D\in[-\lambda,1]$; the total reward
scales the penalty by $w_3$. The cap limits the positive incentive
to list more factors. We reserve the choice of $\lambda$ for
validation before test evaluation.

\subsection{Data construction from rollout uncertainty}
\label{sec:data}

The training set mixes single-factor samples, which grow through online
badcases (\S\ref{sec:deployment}), with multi-factor samples as the fixed
joint anchor.

Difficulty is assigned without rolling out the joint task: a model
trained only on single-factor samples, queried $R=8$ times per image and
factor, gives a per-factor profile. With $k_i\in\{0,\dots,R\}$ correct rollouts for factor
$i$, a sample is \textbf{hard} if $\min_i k_i=0$, \textbf{easy} if
$\min_i k_i=R$, and \textbf{medium} otherwise; checked in this order, the
layers are exclusive. Samples with fewer than $R$ completed
rollouts or a label annotators marked \emph{suspected} are discarded (Table~\ref{tab:layers}).
Online single-factor badcases only reach hard and medium: hard to SFT,
medium to GRPO.

\begin{table}[t]
\centering
\small
\caption{Rollout-uncertainty layers and the clean subset.}
\label{tab:layers}
\begin{tabular}{@{}lll@{}}
\toprule
Layer & Definition & Use \\
\midrule
hard & $\min_i k_i=0$ & SFT \\
easy & $\min_i k_i=R$ & SFT/GRPO half \\
medium & otherwise & vote-based split \\
clean & all factor majorities $=$ gold & think-chain source \\
\bottomrule
\end{tabular}
\end{table}

\paragraph{How each layer trains.} If all eight initial
rollouts fail on any factor, we route the example to SFT to supply a
demonstration. Medium single-factor examples go to GRPO. For medium
joint examples, a normal majority with at least one violation vote on
any factor triggers SFT routing; the remainder go to GRPO. We split
easy examples evenly between the two stages. Only examples for which
all factor majorities agree with gold supply supervised reasoning
traces. Other SFT examples use the no-think format.

This initial profile determines the split. After SFT, a separate
eight-rollout pass computes $b_i$ on the disjoint GRPO set for
Eq.~\ref{eq:vote-decoy}. These new votes affect scoring only.

\subsection{Deployment and data flywheel}
\label{sec:deployment}

\begin{figure*}[t]
\centering
\includegraphics[width=\textwidth]{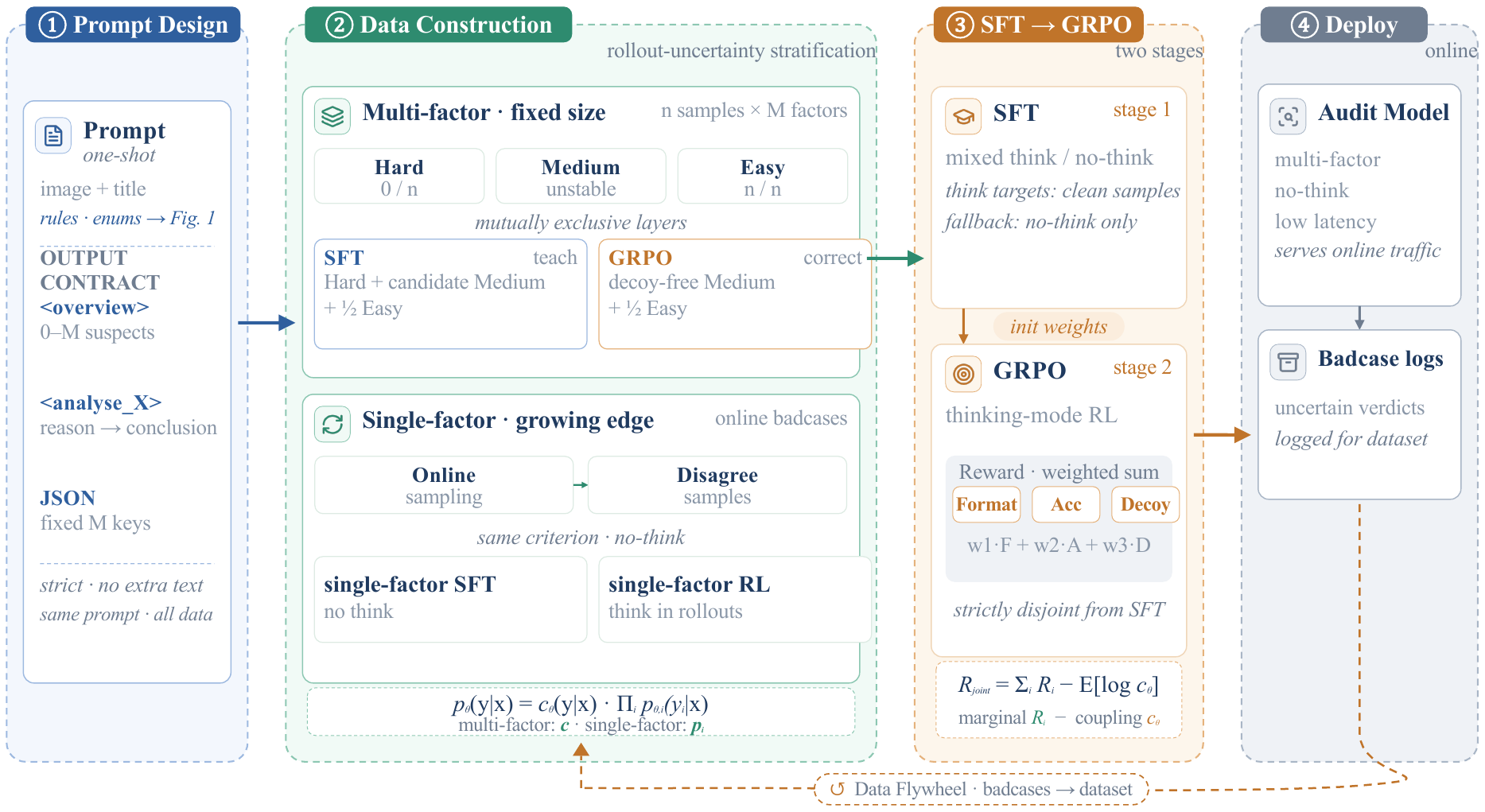}
\caption{Data construction and flywheel. Multi-factor samples are stratified
by rollout uncertainty into hard/medium/easy; single-factor badcases enter
from online serving, where hard goes to SFT and medium to GRPO; the dashed
loop closes the deployment cycle. The decoy-free routing
label refers to the initial vote split in Section~\ref{sec:data}. Between stages 1 and 2 the frozen SFT
model supplies eight fresh votes per factor for $D$ in Eq.~\ref{eq:vote-decoy}.}
\label{fig:pipeline}
\end{figure*}

Online serving uses multi-factor no-think: one forward pass returns the
$M$-key JSON. Wrong or wavering cases enter a badcase log where annotators
label only the failed factors; this stream scales with traffic and
retrains the policy, while the fixed joint set anchors
the coupling structure (Figure~\ref{fig:pipeline}).

\subsection{When marginal supervision transfers}
\label{sec:theory}

We state when single-factor
supervision reduces joint risk.

For any model output distribution define the coupling term
\begin{equation}
c_\theta(y\mid x) :=
\frac{p_\theta(y\mid x)}{\prod_{i=1}^{M}p_{\theta,i}(y_i\mid x)},
\end{equation}
so that the identity
\begin{equation}
p_\theta(y\mid x)=c_\theta(y\mid x)\prod_{i=1}^{M}p_{\theta,i}(y_i\mid x)
\label{eq:decomp}
\end{equation}
holds without assumption; $c_\theta$ absorbs every dependence the
marginals miss. Taking expectations over a data
distribution $D$ gives the exact risk decomposition
\begin{equation}
R_{\text{joint}}(\theta)=\sum_{i=1}^{M}R_i(\theta)
-\mathbb{E}_D[\log c_\theta],
\label{eq:risk}
\end{equation}
where $R_i=\mathbb{E}_D[-\log p_{\theta,i}]$ and
$C_\theta:=\mathbb{E}_D[\log c_\theta]$. The second term is the model's
coupling on data---the total correlation only when $p_\theta=D$.

\textbf{Assumptions.} Let $D$ denote the badcase stream and
$\theta_0\to\theta_t$ one flywheel update trained on it.
\begin{itemize}
\item \textbf{(A1) Template equivalence.} A single-factor prompt must induce
the marginal of the multi-factor prompt,
$\tilde p_{\theta,i}(y_i\mid x)\approx p_{\theta,i}(y_i\mid x)$. They
share the rule book and answer vocabulary (Figure~\ref{fig:prompt}), so
the gap is the prompt itself; if large, the gain is multi-task transfer.
\item \textbf{(A2) Coupling stationarity.} $c_{\theta_t}\approx c_{\theta_0}$,
since the fixed joint set and the GRPO KL penalty hold the coupling in
place; hence $C_{\theta_t}-C_{\theta_0}$ is small relative to
$\sum_i\Delta R_i$.
\end{itemize}

\textbf{Proposition.} Under A1--A2
\begin{equation}
\begin{split}
R_{\text{joint}}(\theta_t)-R_{\text{joint}}(\theta_0)
&=\sum_{i=1}^{M}\Delta R_i
-\big(C_{\theta_t}-C_{\theta_0}\big)\\
&\approx\sum_{i=1}^{M}\Delta R_i<0,
\end{split}
\end{equation}
where $\Delta R_i:=R_i(\theta_t)-R_i(\theta_0)$. The first equality is
exact; the second follows from A2. Assuming the update reduces each $R_i$ on
$D$ (single-factor badcases), $\sum_i\Delta R_i<0$, and joint risk falls by
that sum.

\textbf{Proof.} Subtracting Eq.~\eqref{eq:risk} at $\theta_0$ from its value
at $\theta_t$ gives the first equality; A2 removes the coupling
difference. A single-factor sample $(x,y_i)$ supplies only the marginal
likelihood $-\log p_{\theta,i}(y_i\mid x)$, the marginal inside $p_\theta$
by A1; the loss has no term in $\log c_\theta$, so the update pushes $R_i$
alone. The accuracy term is equally blind to such interactions.

\textbf{What the proof leaves to design.} First, marginals do not identify
coupling: two
joints can share marginals yet differ in total correlation, so no
single-factor data can distinguish them
(Appendix~\ref{sec:appendix_marginals}); the decoy behavior lies in this
unidentified part and is supervised directly. Second, local additivity---$r:=p(y_i\mid x,y_{-i})/p_i(y_i\mid x)\approx1$,
with $y_{-i}$ the other factors---is a slice property, not a data-source
one: with A1, the single-factor prompt matches the multi-factor one
conditional on the other factors. If only factor $i$ is wrong and
$c_\theta$ is unchanged, $\Delta R_{\text{joint}}=\Delta R_i$: the gain
transfers one-for-one. Coupling drift breaks stationarity and a
coupling-dominated slice violates $r\approx1$; these errors cap a
single-factor flywheel and explain why joint samples need periodic refresh.

\section{Experiments}

\subsection{Setup}

We fine-tune Qwen3.5-9B on 48{,}540 single-factor and 7{,}003
multi-factor samples. We evaluate on two held-out splits of our
E-commerce Material-Image Audit set (EMIA): the coarse-grained
\textbf{EMIA-Coarse} (2000 images, image-level pass/reject labels only) and
the fine-grained \textbf{EMIA-Fine} (1000 images, all seven factors).
Alpha-channel images are composited onto a green canvas so cutout damage is
visible. We compare against the untuned Qwen3.5-9B,
Qwen3.6-27B, Gemma4-31B,
GLM-5.3-Flash, DeepSeek-V4.1-Flash (1017), Kimi-K3, and GPT-5.5.

\subsection{Image-level results}

Table~\ref{tab:image} reports both splits; since any violation blocks the
case, reject F1 is the headline metric. FlyAudit achieves the highest reject F1 on both splits, exceeding
the strongest baseline by 7.64 percentage points on EMIA-Fine
and 21.36 points on EMIA-Coarse. On Fine, Qwen3.5-9B has
slightly higher recall (0.9249 vs. 0.9213), but FlyAudit achieves
higher precision (0.9359 vs. 0.6393). See
Appendix~\ref{sec:appendix_factor} for the factor breakdown.

\begin{table*}[t]
\centering
\small
\setlength{\tabcolsep}{4pt}
\caption{Image-level results. Rej P/R are reject precision/recall;
Rej F1 is the blocking metric; parse failures count as pass; bold marks the best score in each column. $^{\dagger}$the 1017 version.}
\label{tab:image}
\begin{tabular*}{\textwidth}{@{\extracolsep{\fill}}l rrr rrr@{}}
\toprule
& \multicolumn{3}{c}{EMIA-Fine} & \multicolumn{3}{c}{EMIA-Coarse} \\
\cmidrule(lr){2-4}\cmidrule(lr){5-7}
Model & Rej P\,$\uparrow$ & Rej R\,$\uparrow$ & Rej F1\,$\uparrow$
      & Rej P\,$\uparrow$ & Rej R\,$\uparrow$ & Rej F1\,$\uparrow$ \\
\midrule
Qwen3.5-9B & 0.6393 & \textbf{0.9249} & 0.7560
          & 0.6641 & 0.7536 & 0.7060 \\
Qwen3.6-27B & 0.8836 & 0.8103 & 0.8454
          & 0.8566 & 0.4737 & 0.6100 \\
Gemma4-31B & 0.8711 & 0.7747 & 0.8201
       & 0.8500 & 0.4384 & 0.5785 \\
GLM-5.3-Flash & 0.8940 & 0.7668 & 0.8255
        & 0.8876 & 0.5053 & 0.6440 \\
DeepSeek-V4.1-Flash$^{\dagger}$ & 0.7568 & 0.8854 & 0.8161
        & 0.7768 & 0.5750 & 0.6608 \\
Kimi-K3 & \textbf{0.9728} & 0.5652 & 0.7150
        & 0.9551 & 0.1624 & 0.2776 \\
GPT-5.5 & 0.9650 & 0.7628 & 0.8521
        & 0.9533 & 0.3897 & 0.5532 \\
\midrule
FlyAudit & 0.9359 & 0.9213 & \textbf{0.9285}
         & \textbf{0.9638} & \textbf{0.8793} & \textbf{0.9196} \\
\bottomrule
\end{tabular*}
\end{table*}

\subsection{Ablations}
\label{sec:ablation}

\begin{figure*}[!t]
\centering
\includegraphics[width=\textwidth]{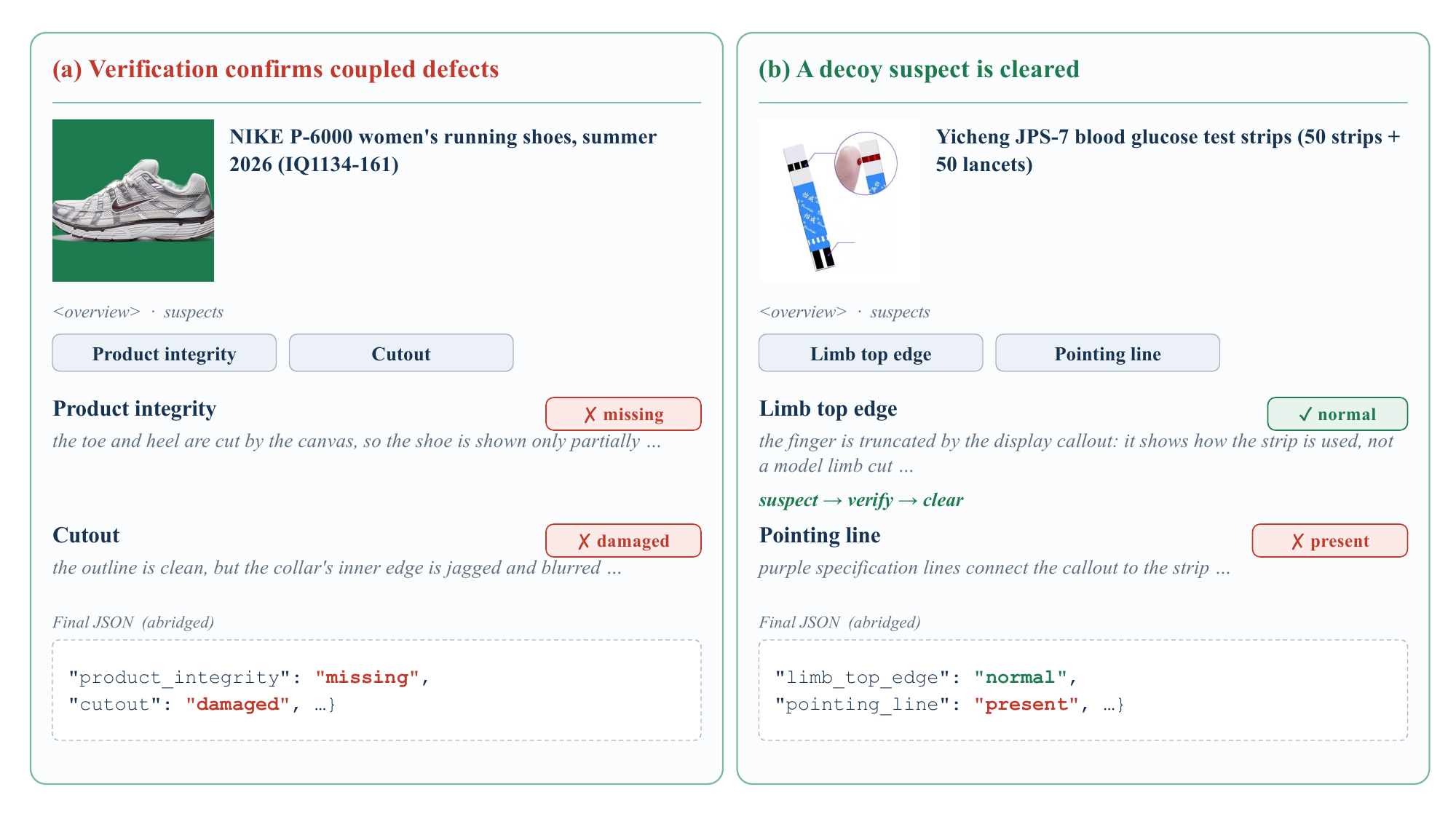}
\caption{Two outputs of the full three-step protocol (translated from
Mandarin; reasons abridged). (a) Routine detection. (b) A decoy cleared at
verification.}
\label{fig:cases}
\end{figure*}

Table~\ref{tab:ablation} compares two supervised controls and two GRPO variants.

\begin{table}[t]
\centering\small
\setlength{\tabcolsep}{3pt}
\caption{EMIA-Coarse ablations. The first three rows report earlier runs.}
\label{tab:ablation}
\begin{tabular}{lrrr}
\toprule
Variant & Rej P & Rej R & Rej F1 \\
\midrule
SFT (RL init) & 0.9429 & 0.8122 & 0.8727 \\
SFT all data & 0.9394 & 0.8296 & 0.8811 \\
\midrule
GRPO w/o Decoy & 0.9437 & 0.8447 & 0.8915 \\
GRPO + Decoy & \textbf{0.9638} & \textbf{0.8793} & \textbf{0.9196} \\
\bottomrule
\end{tabular}
\end{table}

The first two rows compare SFT data coverage. The final pair
evaluates the complete Decoy reward in Eq.~\ref{eq:vote-decoy}.
The control sets $w_3=0$, retaining format and accuracy rewards.
Compared with the earlier GRPO control, the full model scores
2.01 percentage points higher in precision, 3.46 in recall, and
2.81 in F1. This comparison does not isolate the contributions
of the two reward terms.

\subsection{Analysis}
\label{sec:analysis}

On EMIA-Coarse, the untuned 9B model has higher reject recall than
precision, while the larger baselines show the opposite pattern.
To test whether the new score discourages excessive listing at the
cost of missing violations, we pair image-level precision and recall
with the diagnostics in Appendix~\ref{sec:appendix_training}.

\subsection{Case study}
\label{sec:case}

Figure~\ref{fig:cases} traces the three steps on two images. In (a) both
suspects are confirmed and nothing needs clearing; the boundary notes
(\S\ref{sec:prompt_multi}) keep the confusable pair apart. In (b) the
overview lists two suspects: the truncated finger resembles a limb cut,
but analyse identifies it as a usage display and clears it; the pointing line remains a violation.
This example illustrates the output protocol. Credit for clearing the
finger would require at least one post-SFT violation vote and a normal
gold label. The figure alone does not establish eligibility.

\section{Conclusion}
FlyAudit audits seven factors in a single call. A fixed joint set
anchors training as online errors supply additional single-factor
labels. We separate initial data routing from post-SFT scoring and
use frozen votes to distinguish two kinds of correctly cleared suspects.
FlyAudit achieves reject F1 scores of 92.85\% on EMIA-Fine and
91.96\% on EMIA-Coarse. On Coarse, the full model exceeds the earlier
GRPO control without Decoy by 2.81 F1 points.

\section*{Limitations}

The study focuses on e-commerce images, where the seven rules,
their coupling patterns, and the title-dependent check are domain-specific.
Whether the joint call, decoy reward, and flywheel transfer to other
multi-label settings, such as industrial inspection or medical imaging, is
untested and requires dedicated experiments.

Eight votes can miss rare but legitimate ambiguities. A systematic
mistake by the frozen model can also make an easy negative eligible
for credit. The reward checks structured outputs and labels; it
cannot establish whether the cited visual evidence is faithful.
The additional sampling pass costs eight single-factor generations
per annotated GRPO factor during training. Online inference uses the
joint prompt alone.

\bibliography{refs}

\begin{thebibliography}{23}
\providecommand{\natexlab}[1]{#1}

\bibitem[{Bai et~al.(2025)Bai, Chen, Liu, Wang, Ge, Song, Dang, Wang, Wang, Tang et~al.}]{bai2025qwen25vl}
Shuai Bai, Keqin Chen, Xuejing Liu, Jialin Wang, Wenbin Ge, Sibo Song, Kai Dang, Peng Wang, Shijie Wang, Jun Tang, et~al. 2025.
\newblock {Qwen2.5-VL} technical report.
\newblock \emph{arXiv preprint arXiv:2502.13923}.

\bibitem[{Chen et~al.(2024)}]{chen2024internvl}
Zhe Chen et~al. 2024.
\newblock {InternVL}: Scaling up vision foundation models and aligning for generic visual-linguistic tasks.
\newblock In \emph{Proceedings of the IEEE/CVF Conference on Computer Vision and Pattern Recognition}.

\bibitem[{{DeepSeek-AI}(2025)}]{deepseek2025r1}
{DeepSeek-AI}. 2025.
\newblock {DeepSeek-R1}: Incentivizing reasoning capability in {LLMs} via reinforcement learning.
\newblock \emph{arXiv preprint arXiv:2501.12948}.

\bibitem[{{DeepSeek-AI}(2026)}]{deepseek2026v41flash}
{DeepSeek-AI}. 2026.
\newblock {DeepSeek-V4.1-Flash}: Pushing the limits of {KV} cache compression.
\newblock \emph{arXiv preprint arXiv:2609.19969}.

\bibitem[{{Gemma Team}(2026)}]{gemma2026gemma4}
{Gemma Team}. 2026.
\newblock {Gemma 4} technical report.
\newblock \emph{arXiv preprint arXiv:2607.02770}.

\bibitem[{Geng et~al.(2025)Geng, Cooper, Moskal et~al.}]{jsonschemabench}
Saibo Geng, Hudson Cooper, Micha{\l} Moskal, et~al. 2025.
\newblock {JSONSchemaBench}: A rigorous benchmark of structured outputs for language models.
\newblock \emph{arXiv preprint arXiv:2501.10868}.

\bibitem[{{GLM-5-Team}(2026)}]{glm2026glm5}
{GLM-5-Team}. 2026.
\newblock {GLM-5}: from vibe coding to agentic engineering.
\newblock \emph{arXiv preprint arXiv:2602.15763}.

\bibitem[{{Kimi Team}(2026)}]{kimi2026k3}
{Kimi Team}. 2026.
\newblock {Kimi K3}: Open frontier intelligence.
\newblock \emph{arXiv preprint arXiv:2607.24653}.

\bibitem[{Levi et~al.(2025)Levi, Levi, Mishra, and Morra}]{levi2025moderators}
Adi Levi, Or~Levi, Sardhendu Mishra, and Jonathan Morra. 2025.
\newblock {AI} vs. human moderators: A comparative evaluation of multimodal {LLMs} in content moderation for brand safety.
\newblock \emph{arXiv preprint arXiv:2508.05527}.

\bibitem[{Liang et~al.(2025)Liang, Shi, Shen, Wang, Wen, Mehrani, Chen, Wu, and Zhang}]{liang2025retrieval}
Hanzhong Liang, Jinghao Shi, Xiang Shen, Zixuan Wang, Vera Wen, Ardalan Mehrani, Zhiqian Chen, Yifan Wu, and Zhixin Zhang. 2025.
\newblock Embedding-based retrieval in multimodal content moderation.
\newblock \emph{arXiv preprint arXiv:2507.01066}.

\bibitem[{Liu et~al.(2023)Liu, Li, Wu, and Lee}]{liu2023llava}
Haotian Liu, Chunyuan Li, Qingyang Wu, and Yong~Jae Lee. 2023.
\newblock Visual instruction tuning.
\newblock In \emph{Advances in Neural Information Processing Systems}, volume~36.

\bibitem[{Lu et~al.(2026{\natexlab{a}})}]{lu2026case}
Qi~Lu et~al. 2026{\natexlab{a}}.
\newblock Case as judge: A policy-decoupled framework for training-free content moderation.
\newblock \emph{arXiv preprint arXiv:2611.11812}.

\bibitem[{Lu et~al.(2026{\natexlab{b}})}]{lu2026rulesafe}
Zhifeng Lu et~al. 2026{\natexlab{b}}.
\newblock {RuleSafe-VL}: Evaluating rule-conditioned decision reasoning in vision-language content moderation.
\newblock \emph{arXiv preprint arXiv:2605.07760}.

\bibitem[{Luo et~al.(2026)Luo, Sheng, Huang, Wan, Wang, Yang, Wang, and Chen}]{luo2026flywheel}
Yuhao Luo, Zihao Sheng, Zilin Huang, Zhengyang Wan, Boyue Wang, Ruolin Yang, Shuai Wang, and Sikai Chen. 2026.
\newblock A failure-driven data flywheel for post-training vision-language-action models.
\newblock \emph{arXiv preprint arXiv:2611.34698}.

\bibitem[{{Qwen Team}(2026{\natexlab{a}})}]{qwen2026qwen35omni}
{Qwen Team}. 2026{\natexlab{a}}.
\newblock {Qwen3.5-Omni} technical report.
\newblock \emph{arXiv preprint arXiv:2604.15804}.

\bibitem[{{Qwen Team}(2026{\natexlab{b}})}]{qwen3.6-27b}
{Qwen Team}. 2026{\natexlab{b}}.
\newblock \href {https://qwen.ai/blog?id=qwen3.6-27b} {{Qwen3.6-27B}: Flagship-level coding in a {27B} dense model}.

\bibitem[{Settles(2009)}]{settles2009active}
Burr Settles. 2009.
\newblock Active learning literature survey.
\newblock Technical Report Computer Sciences Technical Report 1648, University of Wisconsin--Madison.

\bibitem[{Shao et~al.(2024)Shao, Wang, Zhu, Xu, Song, Bi, Zhang, Zhang, Li, Wu, and Guo}]{shao2024deepseekmath}
Zhihong Shao, Peiyi Wang, Qihao Zhu, Runxin Xu, Junxiao Song, Xiao Bi, Haowei Zhang, Mingchuan Zhang, Y.~K. Li, Y.~Wu, and Daya Guo. 2024.
\newblock {DeepSeekMath}: Pushing the limits of mathematical reasoning in open language models.
\newblock \emph{arXiv preprint arXiv:2402.03300}.

\bibitem[{Shrivastava et~al.(2016)Shrivastava, Gupta, and Girshick}]{shrivastava2016ohem}
Abhinav Shrivastava, Abhinav Gupta, and Ross Girshick. 2016.
\newblock Training region-based object detectors with online hard example mining.
\newblock In \emph{Proceedings of the IEEE Conference on Computer Vision and Pattern Recognition}.

\bibitem[{Watanabe(1960)}]{watanabe1960information}
Satosi Watanabe. 1960.
\newblock Information theoretical analysis of multivariate correlation.
\newblock \emph{IBM Journal of Research and Development}, 4(1):66--82.

\bibitem[{Yuan et~al.(2023)Yuan, Yu, Mittal, Hall, Sajeev, and Chen}]{yuan2023moderation}
Jialin Yuan, Ye~Yu, Gaurav Mittal, Matthew Hall, Sandra Sajeev, and Mei Chen. 2023.
\newblock Rethinking multimodal content moderation from an asymmetric angle with mixed-modality.
\newblock \emph{arXiv preprint arXiv:2305.10547}.

\bibitem[{Zhang et~al.(2026)}]{zhang2026xuanwu}
Zhiqian Zhang et~al. 2026.
\newblock Xuanwu: Evolving general multimodal models into an industrial-grade foundation for content ecosystems.
\newblock \emph{arXiv preprint arXiv:2603.29211}.

\bibitem[{Zhu et~al.(2025)Zhu, Wang, Chen, Liu, Ye et~al.}]{internvl3}
Jinguo Zhu, Weiyun Wang, Zhe Chen, Zhaoyang Liu, Shenglong Ye, et~al. 2025.
\newblock {InternVL3}: Exploring advanced training and test-time recipes for open-source multimodal models.
\newblock \emph{arXiv preprint arXiv:2504.10479}.

\end{thebibliography}

\appendix
\section{Prompts}
\label{sec:prompts}

The prompts below are English translations of the deployed Mandarin
prompts, abridged with ellipses; the translation preserves the rules and
the output contract. The production multi-factor template also carries a
color-match rule whose verdict is not part of EMIA, so we omit it here and
keep the seven audited factors.

\subsection*{Why one joint call}

The multi-factor call looks unwieldy---seven rules, a demo, and a seven-key
answer all in one request---but it is the serving prompt for three reasons.
Operationally, online auditing must finish in one call; querying factors
separately would forfeit the single-pass path. Semantically, some factors
are only jointly decidable---the boundary notes for stitching, cutout, and
cutting exist so that one defect is assigned once---and isolated calls
cannot compare competing explanations. Mechanically, the protocol
decomposes the joint answer into listing, per-candidate verification, and a
fixed-order final JSON, so the model checks suspects one at a time rather
than comparing all factors in parallel.

\subsection{Multi-factor prompt}
\label{sec:prompt_multi}

\begin{promptbox}{Multi-factor prompt template}
\textbf{Role and task.} You are an e-commerce platform image auditor.
Check the image against all rules below, using the title as a reference,
and return one fixed-key JSON.

\textbf{Violation-factor rules.}

\textit{Limb top edge.} A human limb is truncated and its gap to the image
edge exceeds 5\% of the image width or height\ldots{}
Answer: not touching the edge / normal.

\textit{Product integrity.} A product part is cut off, or only part of the
product is shown, so the full specification or size is not conveyed\ldots{}
Answer: complete / missing.

\textit{Pointing line.} Specification or part-pointing lines; use and
function indicators, text and product borders, and clothing design
elements are excluded\ldots{} Answer: present / none.

\textit{Title match.} Extract the product subject from the title and check
that the corresponding product appears in the image; text inside the
image, hangtags, renderings, and logos do not count\ldots{}
Answer: match / conflict.

\textit{Cutout.} Broken product edges, or a cut-off image corner
that breaks the product, model, text, or logo\ldots{} If the title and the
image content conflict, judge only cutout damage. Answer: intact / damaged.

\textit{Stitching.} A grid layout joined from image rectangles along their
edges, with a visible white frame or seam; multiple objects on a solid
background do not count\ldots{} Answer: stitched / normal.

\textit{Cutting.} A non-object-shaped border, or the object cut
horizontally or vertically with a clear dividing line; polygonal gaps do
not count\ldots{} Answer: cut / clean.

\textbf{Output protocol.} Step one lists the suspected factors:
\begin{Verbatim}[fontsize=\scriptsize]
<overview>
<factors>{factor 1}, {factor 2}</factors>
</overview>
\end{Verbatim}
Step two verifies each listed factor, one block per suspect, and is
skipped when the overview is empty:
\begin{Verbatim}[fontsize=\scriptsize]
<analyse_{factor}>
<reason>{visual evidence and reasoning}</reason>
<conclusion>{verdict}</conclusion>
</analyse_{factor}>
\end{Verbatim}
Step three outputs only the JSON, with all keys in fixed order:
\begin{Verbatim}[fontsize=\scriptsize]
{"limb_top_edge": "not_touching|normal",
 "product_integrity": "complete|missing",
 "pointing_line": "present|none",
 "title_match": "match|conflict",
 "cutout": "intact|damaged",
 "stitching": "stitched|normal",
 "cutting": "cut|clean"}
\end{Verbatim}
The deployed keys are the Chinese factor names; the title is supplied last.
\end{promptbox}

\subsection{Single-factor prompts}
\label{sec:prompt_single}

A single-factor prompt keeps one rule and asks for the verdict directly,
without the overview and analyse blocks. We show two.

\begin{promptbox}{Cutout (title-dependent)}
\textbf{Task.} Using the title as a reference, judge whether the image has
``cutout damage.''

Note: broken product edges, or a cut-off image corner that breaks the
product, model, text, or logo, count as damage; if title and image
conflict, judge only cutout damage; slight edge noise or fringing may be
passed\ldots{}

Output format (strictly): ``intact'' or ``damaged.''

Title follows.
\end{promptbox}

\begin{promptbox}{Stitching (title-free)}
\textbf{Task.} You are an e-commerce platform auditor. Judge whether the
image is a ``stitched image.''

Note: a grid layout assembled from image rectangles, joined along their
edges with a visible white frame or seam; multiple objects on a solid
background do not count as stitched\ldots{}

Output format (strictly): ``stitched'' or ``normal.''
\end{promptbox}

\section{Why Marginals Do Not Identify Coupling}
\label{sec:appendix_marginals}

Section~\ref{sec:theory} notes that marginals cannot identify coupling. The
distributions $(0.4,0.1,0.1,0.4)$ and $(0.3,0.2,0.2,0.3)$ share the same
marginals but differ in total correlation; Table~\ref{tab:tc} lists both
joints, and we spell out the arithmetic. Consider two binary factors and fix an image $x$; write
$p(y_1,y_2)$ for $p_\theta(y_1,y_2\mid x)$ and $p_i$ for its two marginals.
The total correlation of the joint is
\begin{equation}
\mathrm{TC}(p)=\sum_{i=1}^{2}H(p_i)-H(p)
=\mathbb{E}_p[\log c_\theta],
\end{equation}
in nats: it is the coupling term of Eq.~\eqref{eq:risk} evaluated on the
model's own joint rather than on the data.

\begin{table}[h]
\centering
\small
\begin{tabular}{lcccc}
\toprule
& $(0,0)$ & $(0,1)$ & $(1,0)$ & $(1,1)$ \\
\midrule
$p$   & $0.4$ & $0.1$ & $0.1$ & $0.4$ \\
$p'$  & $0.3$ & $0.2$ & $0.2$ & $0.3$ \\
\midrule
marginals & \multicolumn{4}{c}{$p_1=p_2=(0.5,0.5)$ for both} \\
$\mathrm{TC}$ & \multicolumn{4}{c}{$0.193$ for $p$, $0.020$ for $p'$} \\
\bottomrule
\end{tabular}
\caption{Two joints over two binary factors with identical marginals and
different total correlation. Cells are listed in the order
$(0,0),(0,1),(1,0),(1,1)$; $\mathrm{TC}$ is in nats.}
\label{tab:tc}
\end{table}

Because both marginals are Bernoulli$(0.5)$, every cell has product
$p_1p_2=0.25$, so each term is $p\log(4p)$:
\begin{align*}
\mathrm{TC}(p)
&=2\cdot0.4\ln\frac{0.4}{0.25}+2\cdot0.1\ln\frac{0.1}{0.25}\\
&=0.8\ln 1.6+0.2\ln 0.4\approx0.193,\\
\mathrm{TC}(p')
&=2\cdot0.3\ln\frac{0.3}{0.25}+2\cdot0.2\ln\frac{0.2}{0.25}\\
&=0.6\ln 1.2+0.4\ln 0.8\approx0.020 .
\end{align*}

The two joints differ only in whether the factors agree: they agree with
probability $0.8$ under $p$ and $0.6$ under $p'$ (correlation $0.6$ versus
$0.2$), while a single label $y_1$ is Bernoulli$(0.5)$ under either joint.
A single-factor sample therefore reveals $p_1$ or $p_2$ and nothing about
$c_\theta$: any amount of such data leaves the two candidates equally
likely. This is the gap that A2 cannot close, and the reason the decoy term
supervises the clearing behavior on joint samples directly rather than
relying on transfer from single-factor badcases.

\section{Training Details}
\label{sec:appendix_training}

\paragraph{Two independent sampling passes.}
The first pass uses the single-factor model to assign training
examples. The second uses the frozen SFT checkpoint on the GRPO
split. Store counts by example and factor, keeping a missing count
distinct from eight normal votes. Only complete eight-vote profiles
define the proposed score. Group advantages depend on the variance
of the total reward across current GRPO completions. Initial
single-factor correctness alone cannot determine that variance.

\paragraph{Worked example.}
Suppose Overview lists three factors. Two are gold normal and
correctly cleared, with three and zero violation votes respectively.
The third is a true violation. Then $n_+=1$, $n_0=1$, and
$D=1/2-\lambda/3$. Omitting the zero-vote suspect would leave the
positive term unchanged and give $D=1/2$.

\begin{table*}[t]
\centering
\footnotesize
\setlength{\tabcolsep}{3pt}
\caption{Per-factor F1 (violation class) on EMIA-Fine. Avg is the mean over
the seven factors.}
\label{tab:factors_all}
\begin{tabular*}{\textwidth}{@{\extracolsep{\fill}}l rrrrrrrr@{}}
\toprule
Factor & \shortstack{Qwen3.5\\-9B} & \shortstack{Qwen3.6\\-27B}
       & \shortstack{Gemma4\\-31B} & \shortstack{GLM-5.3\\-Flash}
       & \shortstack{DeepSeek\\-V4.1-Flash} & \shortstack{Kimi\\-K3}
       & \shortstack{GPT\\-5.5} & Ours \\
\midrule
Cutout            & 0.400 & 0.472 & 0.355 & 0.568 & 0.484 & 0.219 & 0.390 & 0.912 \\
Cutting           & 0.317 & 0.243 & 0.041 & 0.313 & 0.292 & 0.095 & 0.342 & 0.881 \\
Pointing line     & 0.563 & 0.597 & 0.486 & 0.571 & 0.528 & 0.543 & 0.595 & 0.957 \\
Stitching         & 0.647 & 0.653 & 0.636 & 0.830 & 0.700 & 0.769 & 0.681 & 0.812 \\
Product integrity & 0.639 & 0.502 & 0.716 & 0.559 & 0.673 & 0.511 & 0.725 & 0.938 \\
Limb top edge     & 0.626 & 0.397 & 0.262 & 0.598 & 0.259 & 0.168 & 0.458 & 0.921 \\
Title match       & 0.643 & 0.746 & 0.878 & 0.780 & 0.793 & 0.812 & 0.830 & 0.934 \\
\midrule
Avg               & 0.548 & 0.516 & 0.482 & 0.603 & 0.533 & 0.445 & 0.574 & 0.908 \\
\bottomrule
\end{tabular*}
\end{table*}

\paragraph{Planned diagnostics.}
On a held-out factor-labeled set, run the three-step prompt and
measure the share of listed suspects that are gold normal with zero
reference votes, the mean list size, and the fraction of gold
violations included in Overview. Obtain diagnostic votes separately
from the frozen model. Report the positive and penalty components
separately during GRPO. A lower penalty can also reflect shorter
lists, so inspect violation coverage alongside it. Use no-think
outputs for deployment metrics.

\paragraph{Easy samples still need supervision.} The easy layer is the one
layer that looks free: every rollout is already correct, so there is no
error to correct. But the layer is defined jointly---all factors right in
every rollout---so its size is not implied by per-factor accuracy: a joint
verdict is correct only when every factor is, so all-factor accuracy is
bounded above by the weakest single-factor accuracy,
$\mathrm{Acc}_{\text{joint}}\le \min_{i}\mathrm{Acc}_i$, but no matching
lower bound carries over. We therefore keep the layer and split it in half;
SFT anchors format and the joint distribution, and the GRPO half prevents
forgetting and preserves the no-think path.

\paragraph{Only clean samples carry a reasoning chain.} The chain is
assembled from the same single-factor rollouts rather than written anew:
each \texttt{<reason>} comes from a majority-agreeing rollout, Overview
lists violation-voted factors, and Analyse concludes with gold. It is
supervised only when every factor's majority equals gold, lest a reason
contradict the conclusion; other samples train in no-think mode.

\section{Additional Results}
\label{sec:appendix_factor}

\subsection{Factor-Level Results}

Table~\ref{tab:factors_all} breaks down EMIA-Fine by factor across models.
FlyAudit achieves a macro-F1 of 0.908 and the highest F1 on six
of seven factors. Stitching is the exception, where GLM-5.3-Flash
scores 0.830 and FlyAudit scores 0.812.

\subsection{Evaluation Notes}

We map parse failures to pass for the image-level evaluation.
This convention can lower reject recall. Report parse failure
counts separately when comparing operating points
(\S\ref{sec:analysis}).

\end{document}